\documentclass[11pt]{article}
\usepackage[margin=1in]{geometry}
\usepackage{amsmath,amssymb}
\usepackage{graphicx}
\usepackage{booktabs}
\usepackage{caption}
\usepackage{xcolor}
\usepackage[colorlinks=true,linkcolor=blue!50!black,citecolor=blue!50!black,urlcolor=blue!50!black]{hyperref}
\graphicspath{{figs/}}
\newcommand{\Mone}{\ensuremath{M_1}}
\newcommand{\Mtwo}{\ensuremath{M_2}}
\newcommand{\Mdoc}{\ensuremath{M_{\mathrm{doc}}}}
\newcommand{\Mx}{\ensuremath{M_1^{\times}}}

\title{Rarity is Specificity: A Zipf Scaling Law of Context for Rare Words in Large Language Models}
\author{Galen J.\ Wilkerson\\ \small Komplex AI, La Jolla, CA}
\date{Preprint --- December 16, 2026}

\begin{document}
\maketitle

\begin{abstract}
Rare words carry more context than frequent ones, but how much more, and how language models use it, has not been measured cleanly. Using bias-free collision estimators calibrated to read zero on shuffled text, we find a model-free \emph{Zipf law of context}: a word's topical specificity grows as a power of its frequency rank, roughly $r^{0.25}$, across four English corpora and German Wikipedia (exponent $0.22$ vs.\ $0.23$), while next-word predictability stays flat. Language models encode this law. In Phi-3.5 and Qwen3-4B, a rare word on its own strongly predicts its surrounding passage, yet is cheap to replace in running text, where context already supplies the topic; rare words also influence hidden states over longer distances, and occupy more isolated regions of embedding space beyond what frequency explains, across four model families.

Following the curve past rare words does not lead to abstract concepts: across words, phrases, sparse-autoencoder features, sentence clusters and LLM-extracted ideas, rarer units are more specific, not more abstract, and abstraction tracks network depth instead. Finally, we show that power laws inside language models appear in relations (rank--probability curves, spectra, distance decay), not in marginal distributions, which are lognormal (0 of 18 statistics in Phi-3.5 and 0 of 13 in Qwen3-4B pass), and that an apparent document-scale break in context structure is a measurement artifact.
\end{abstract}

\section{Introduction}

Walk down Zipf's curve from \emph{the} to \emph{viola}. Frequency falls roughly as $r^{-1}$, while something else plainly shifts too: \emph{the} appears almost everywhere and pins down little about its surroundings, whereas \emph{viola} brings a specific musical and topical world with it. This paper quantifies the context carried by a lexical or representational unit and addresses three core questions:
\begin{enumerate}
\item \textbf{Is there a law?} Does context-specificity scale systematically with Zipf rank $r$, and in what form?
\item \textbf{Do language models know it?} Is context-specificity encoded and used inside language models beyond what token frequency $f$ alone explains?
\item \textbf{Where does the line lead?} Does extending the curve past rare words lead into abstract concepts or a ``Zipf law of ideas''?
\end{enumerate}

\subsection*{Contributions}
First, we establish a model-free, null-calibrated \textbf{Zipf law of context} in which topical specificity scales as $\sim r^{0.2\text{--}0.3}$ across five corpora and two languages while immediate next-word predictability stays nearly flat (Sec.~\ref{sec:law}). Second, we uncover an \textbf{encoding/redundancy duality}: rare words carry high predictive leverage in isolation yet incur lower replacement cost in running text where surrounding context already establishes the topic (Sec.~\ref{sec:encode}). Third, we identify \textbf{mechanistic signatures} of context-specificity inside language models---embedding isolation across four model families, per-type MLP neuron allocation, and longer-range, slower-decaying hidden-state warp---replicated across a second model (Sec.~\ref{sec:models}). Fourth, we show across the tested proxies that \textbf{rarity is specificity, not abstraction}, with rarer units becoming more specific and atomic rather than more abstract or composed of frequent hubs (Sec.~\ref{sec:abstract}). Fifth, we highlight \textbf{methodological pitfalls} where plug-in estimators, naive power-law fitters, and scale-mismatched rulers create artifacts, showing that power laws characterize relations whereas marginals are predominantly lognormal (Secs.~\ref{sec:zoo}, \ref{sec:ladder}).

\subsection*{Relation to Nearest Prior Work}
Nagata \& Tanaka-Ishii~\cite{nagata2025} recently reformulated Zipf's meaning--frequency law as a \emph{context--frequency law}, showing that dispersion across BERT contextual vectors scales as $f^{\alpha}$ with small $\alpha$ ($\approx0.03$--$0.07$, up to $0.12$). Our study differs by measuring corpus-level context directly without a model-dependent embedding dispersion proxy, calibrating against a shuffled null, evaluating both window context and document-level topic concentration alongside next-word narrowing, and testing how autoregressive language models store and propagate that specificity. Their exponent $\alpha$ is positive, because contextual diversity grows with frequency; our topical specificity falls with frequency ($\Mdoc\propto f^{-0.20}$ to $f^{-0.28}$, Sec.~\ref{sec:law}). The two laws therefore agree in direction, with specificity acting as the inverse of diversity, although the exponents are not directly comparable in magnitude: one is measured in bits of collision divergence and the other in the dispersion of embedding directions. Gerlach, Shi \& Amaral~\cite{gerlach2019} introduced a related null-calibrated document-information measure without establishing a scaling law, and the broad link between rarity and specificity is classical in information retrieval and representation learning~\cite{sparckjones1972,sahinuc2021}. Here we provide the quantitative scaling law, statistical controls, and downstream model signatures.

\section{Data and measures}
\label{sec:data}

\subsection*{Corpora}
\begin{center}\small
\begin{tabular}{lrrl}
\toprule
corpus & words & types & documents\\
\midrule
English Wikipedia & 165M & 1.45M & 253k articles\\
PG-19 books & 198M & 736k & 2{,}000-word blocks\\
OpenAssistant & 9.0M & 77k & 97k messages\\
Simple Wikipedia & 38M & 591k & 2{,}000-word blocks\\
German Wikipedia & 165M & --- & articles\\
\bottomrule
\end{tabular}
\end{center}

\noindent Sources: English and German Wikipedia (\texttt{wikimedia/wikipedia} dumps of 1 November 2023, configurations \texttt{20231101.en} and \texttt{20231101.de})~\cite{wikidumps}, Simple English Wikipedia~\cite{wikidumps}, PG-19 books~\cite{rae2019}, and OpenAssistant messages (\texttt{oasst1} and \texttt{oasst2})~\cite{kopf2023}.

\noindent Words are tokenized as lower-case alphabetic strings while retaining function words (corpus word ranks are computed on these lexical types, whereas model-internal probes operate on model tokens and may reflect subword splits). Across ranks $10$--$10^4$, the rank--frequency exponent lies in $1.06$--$1.16$.

\subsection*{Three Senses of ``Context''}
For a unit $w$, let $q$ denote the distribution observed in association with $w$ and $p$ the corresponding corpus baseline over context items $c$:
\begin{itemize}
\item \Mone\ (window context): $q$ is the distribution of words within $\pm5$ or $\pm50$ positions of $w$.
\item \Mdoc\ (topic concentration): $q$ is the distribution of $w$'s occurrences across documents, with baseline $p$ proportional to document length.
\item \Mtwo\ (next-word narrowing): the collision-probability gain of the immediately following word conditioned on $w$.
\end{itemize}

\subsection*{Estimators}
\begin{figure}[!tbp]\centering
\includegraphics[width=\linewidth]{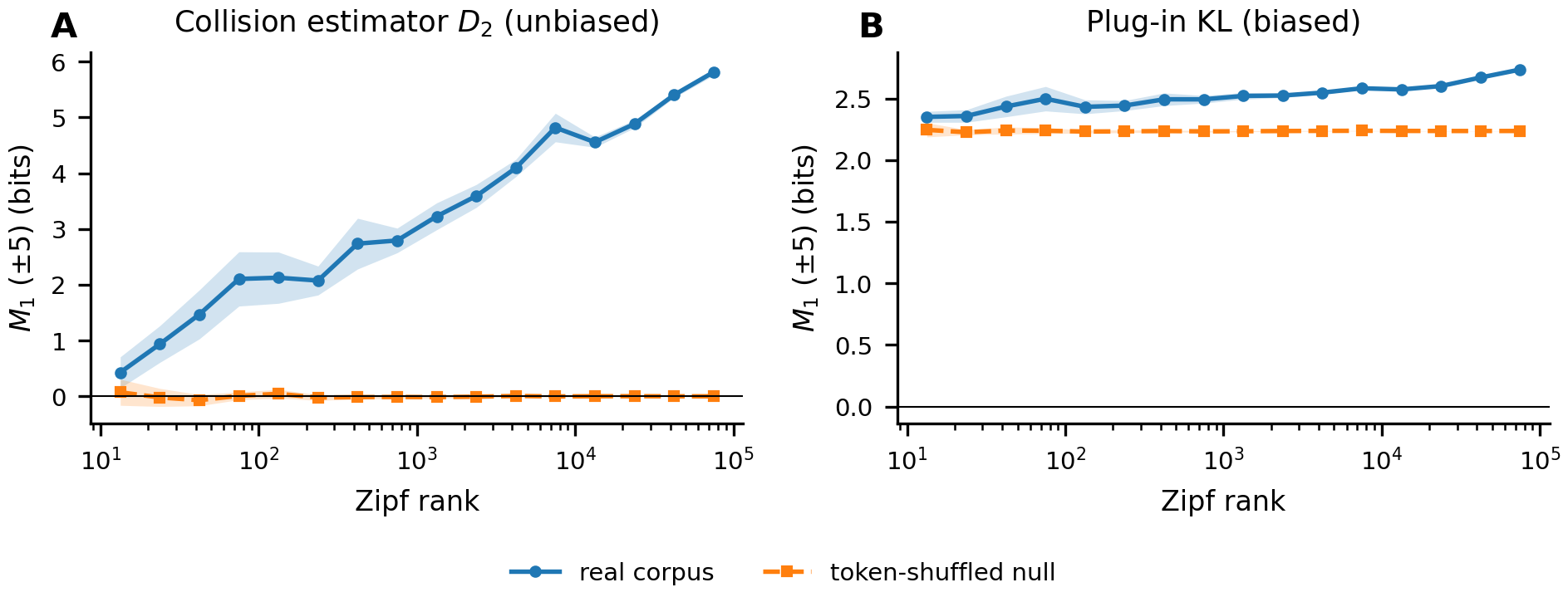}
\caption{\textbf{Estimator calibration} (English Wikipedia, window context \Mone\ within $\pm5$ words, $n=50$ occurrences per word).
\textbf{A}: unbiased collision estimator ($D_2$, bits) vs.\ Zipf rank for the real corpus (blue circles) and a token-shuffled control (orange squares, dashed); the control stays at $\approx0$ bits at every rank.
\textbf{B}: plug-in KL on the same occurrences; the shuffled control reads $\approx2.2$ bits instead of $0$, so finite-sample bias exceeds most of the real signal.
Points are means over words in quarter-decade rank bins; shaded bands are 95\% CIs ($\pm1.96$ bootstrap SE over words, 300 resamples).}
\label{fig:calib}
\end{figure}

Plug-in entropy and KL-divergence estimators suffer from finite-sample bias that varies systematically with occurrence count---the very quantity ordered by rank. To avoid this confound, we use collision (R\'enyi-2) divergence forms, such as
\[
\Mone(w)=\log_2\sum_c q(c)^2/p(c),
\]
computed as an unbiased U-statistic over pairs of \emph{distinct} occurrences. Under the null model, the expectation is identically $0$ bits at every sample size $n$; on token-shuffled corpora all measures stay within $|\cdot|\le0.06$ bits across ranks, whereas plug-in KL exhibits $1$--$6$ bits of $n$-dependent bias (Fig.~\ref{fig:calib}). Every word is evaluated on a fixed sample of $n$ randomly drawn occurrences ($n=50$ primary; $n=20$ or $200$ for extended reach or higher resolution).

\subsection*{Power-Law Fitting}
We classify a distribution as a power law only if it outperforms a lognormal fit by likelihood-ratio test ($p<0.1$) and also beats an exponential fit. Power-law tail exponents $\alpha$ are obtained via exact discrete (Hurwitz-zeta) and continuous maximum-likelihood estimation with a full $x_{\min}$ scan and bootstrap re-selection, recovering $\alpha$ within $\pm0.02$ in synthetic tests (including $\alpha>3$). Because the widely used \texttt{powerlaw} package~\cite{alstott2014} can cluster continuous exponents near $\alpha\approx3$ due to an $x_{\min}$-boundary effect, we use it solely to compute likelihood ratios at our selected $x_{\min}$.

\section{A Zipf law of context}
\label{sec:law}

\begin{figure}[!tbp]\centering
\includegraphics[width=0.49\linewidth]{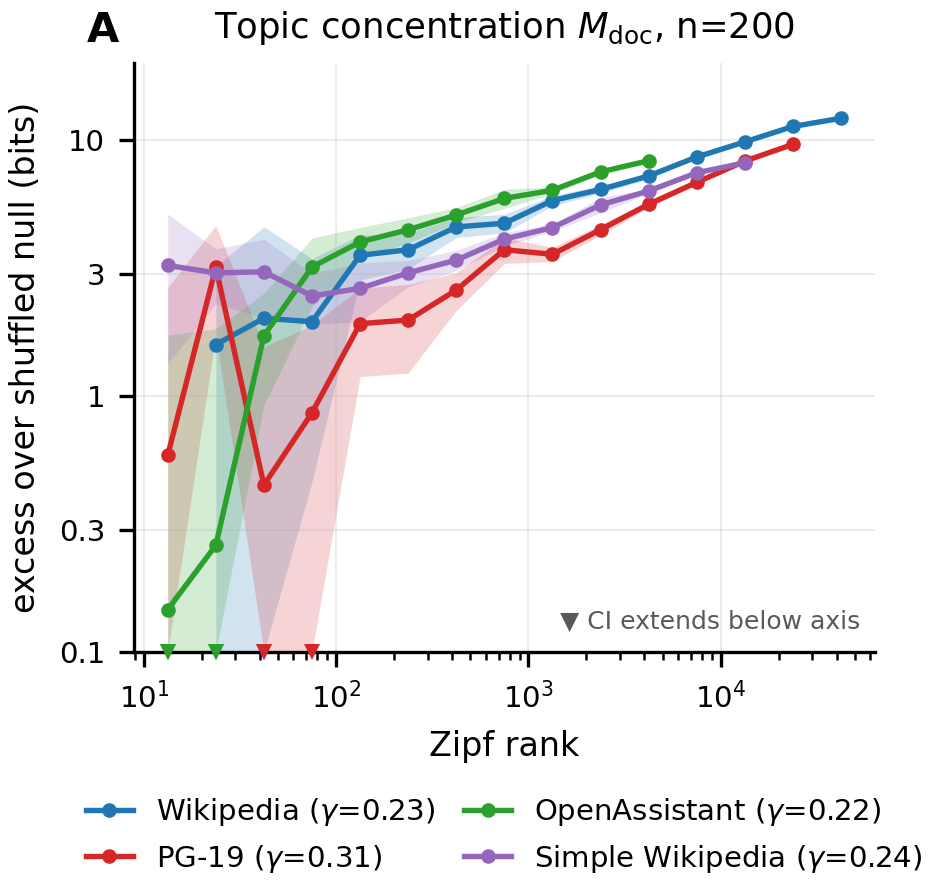}\hfill
\includegraphics[width=0.49\linewidth]{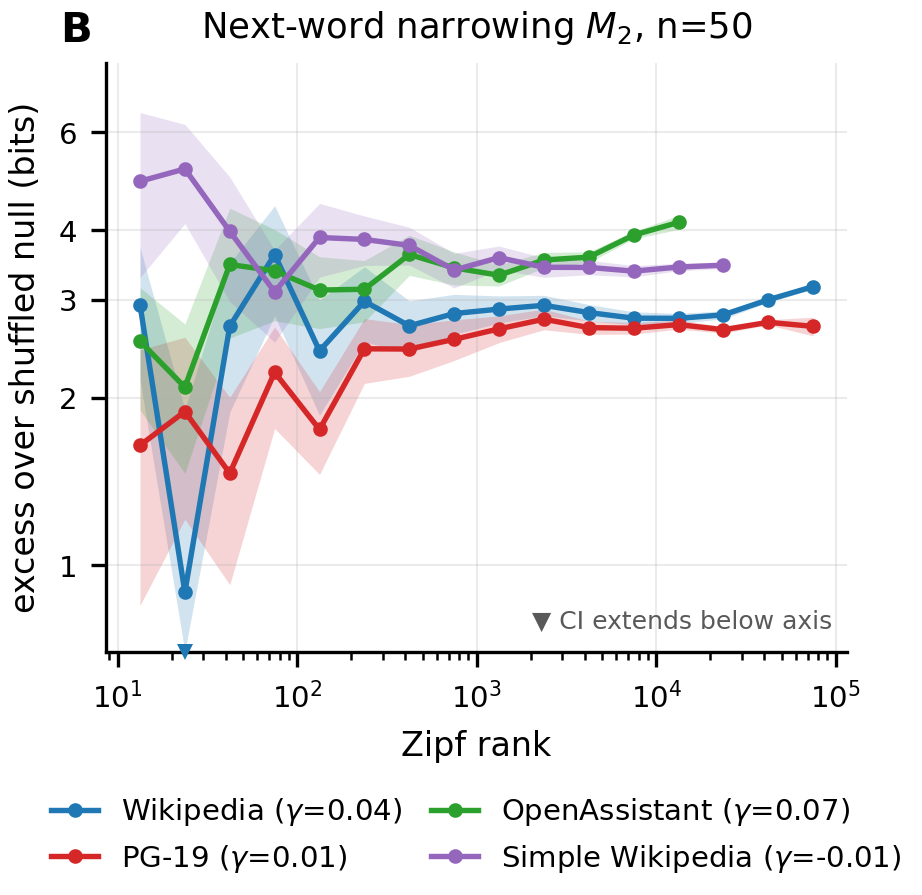}
\caption{\textbf{Context vs.\ Zipf rank} in four English corpora (Wikipedia, PG-19, OpenAssistant, Simple Wikipedia), reported as excess over the token-shuffled null (bits, log scale).
\textbf{A}: topic concentration \Mdoc\ ($n=200$ occurrences per word; 33{,}461 / 29{,}146 / 4{,}376 / 11{,}840 words) rises as an approximate power law over roughly three decades, with fitted exponents $\gamma=0.22$--$0.31$ (legend).
\textbf{B}: next-word narrowing \Mtwo\ ($n=50$; 82{,}412 / 58{,}478 / 10{,}909 / 29{,}738 words) stays nearly flat ($\gamma=-0.01$ to $0.07$).
Points are quarter-decade rank bins; shaded bands are 95\% CIs ($\pm1.96$ bootstrap SE over words, real and null combined). Bands are clipped at the axis limits, and $\blacktriangledown$ marks a CI that extends below the axis (small-$n$ head bins). Bins with excess $\le0$ cannot be shown on the log axis and are omitted.}
\label{fig:law}
\end{figure}

\subsection*{Topic Concentration Follows a Power Law of Rank}
Reported as excess over the shuffled null, document-level specificity \Mdoc\ climbs from $\approx0.2$ bits among the function words at the top of the frequency rank to $8$--$12$ bits in the observable tail, with fitted rank exponents $\gamma$ (where $\Mdoc \propto r^{\gamma}$) in $0.22$--$0.31$ across corpora and local log--log slopes of $0.2$--$0.27$ across roughly three decades (Fig.~\ref{fig:law}). Excluding function words at the very top of the curve, $\Mdoc\propto f^{-0.20}$ in English Wikipedia, $f^{-0.28}$ in PG-19, and $f^{-0.23}$ in OpenAssistant. The negative sign is the counterpart of Nagata \& Tanaka-Ishii's positive diversity exponent~\cite{nagata2025}: specificity falls with frequency where contextual diversity rises.

\subsection*{Window Context Is Concave, and Next-Word Predictability Is Flat}
Local window context \Mone\ rises sharply across high-frequency function words, continues at a slope of $\approx0.15$--$0.25$, and flattens past rank $\sim5{,}000$, rejecting a single power law across all words ($\Delta\mathrm{BIC}$ $25$--$210$) while remaining close to a single scaling law on content words alone ($\gamma=0.14$, $\Delta\mathrm{BIC}$ $0.3$). By contrast, next-word narrowing \Mtwo\ is nearly flat with rank ($\gamma$ between $-0.01$ and $0.07$ across the four corpora, $\sim f^{0}$), indicating that rare words specialize with respect to broader topic rather than immediate next-token grammar.

\subsection*{Robustness}
\begin{figure}[!tbp]\centering
\includegraphics[width=\linewidth]{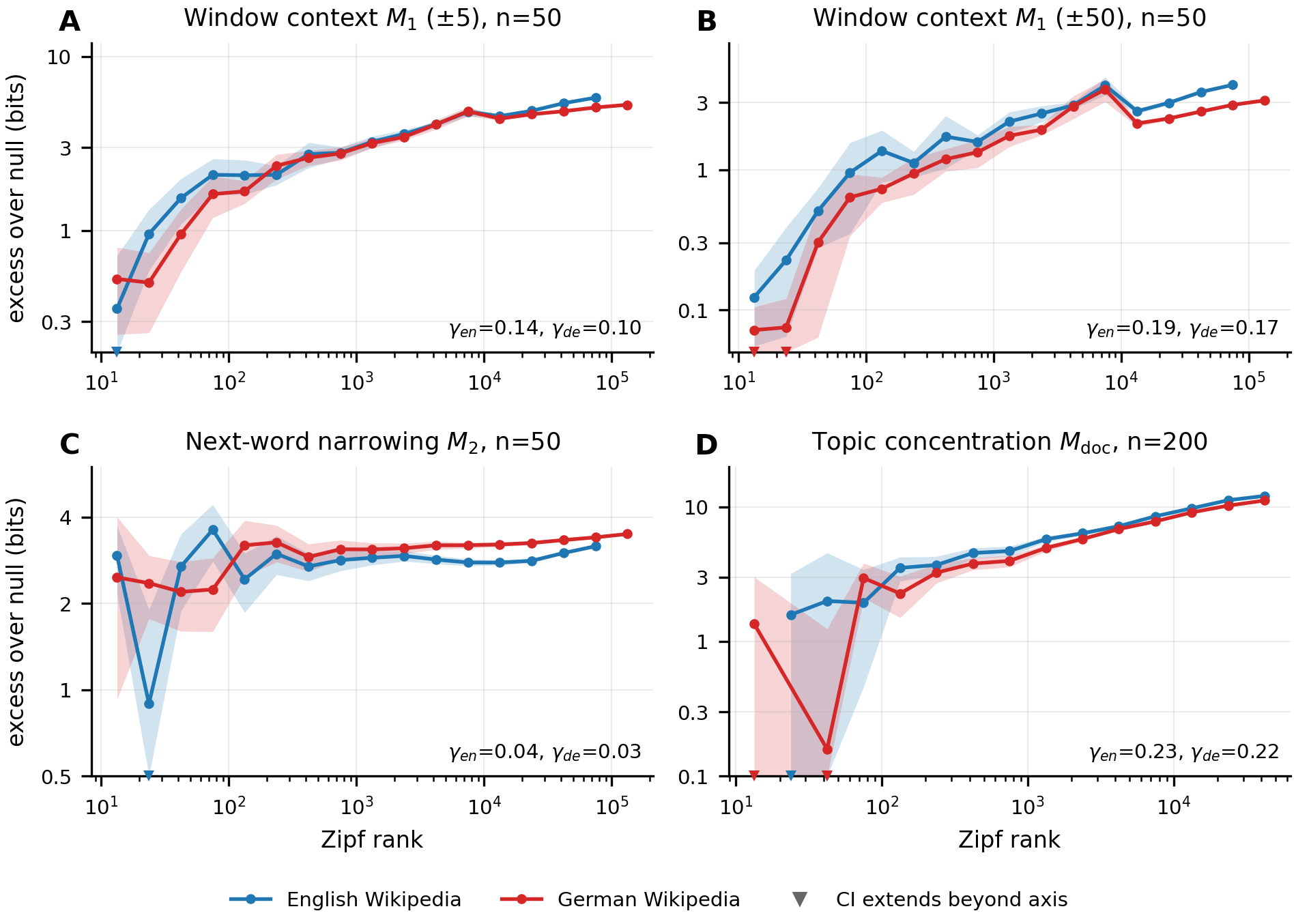}
\caption{\textbf{Replication in German Wikipedia} (165M words, red) against English Wikipedia (blue), using the same estimators, null and binning as Fig.~\ref{fig:law}; excess over the shuffled null in bits (log scale).
\textbf{A}: window context \Mone\ within $\pm5$ words ($n=50$); \textbf{B}: \Mone\ within $\pm50$ words ($n=50$); \textbf{C}: next-word narrowing \Mtwo\ ($n=50$); \textbf{D}: topic concentration \Mdoc\ ($n=200$).
Words evaluated: 82{,}412 English / 139{,}456 German at $n=50$, and 33{,}461 / 48{,}096 at $n=200$.
Fitted exponents (in each panel) agree across languages: \Mdoc\ $\gamma=0.22$ (German) vs.\ $0.23$ (English); \Mone\ $\pm50$: $0.17$ vs.\ $0.19$; \Mone\ $\pm5$: $0.10$ vs.\ $0.14$; \Mtwo\ stays flat ($0.03$ vs.\ $0.04$).
Shaded bands: 95\% CIs ($\pm1.96$ bootstrap SE); $\blacktriangledown$ marks a CI clipped at the lower axis limit.}
\label{fig:german}
\end{figure}

De-bursting to at most one occurrence per document leaves the scaling unchanged, and lowering the occurrence threshold to $n=20$ extends the measurable range to rank $1.8\times10^5$ with the same curve shape. The pattern also replicates on 165M words of German Wikipedia (Fig.~\ref{fig:german}): $\Mdoc$ yields $\gamma=0.22$ (vs.\ $0.23$ in English), $\pm50$ window context yields $0.17$ ($0.19$), and $\pm5$ yields $0.10$ ($0.14$), again with flat \Mtwo\ and rejection of a single power law for window context.

\section{Rare words are compressed context, and redundant in context}
\label{sec:encode}

\subsection*{Cold Start}
When prompted with only a single word after a start token and asked to predict the subsequent 64 tokens or preceding 48 tokens (relative to a random word from the same rarity band), rare words provide strong predictive leverage. In Phi-3.5~\cite{abdin2024}, conditioning on a rare word saves $0.43$ bits/token on following text compared to $0.12$ bits/token for frequent words, with the gain rising toward rarer words (Spearman $\rho$ with log rank $0.54$ following, $0.60$ preceding; Table~\ref{tab:r2}). Knowing the specific word accounts for up to half of the passage's topic-vector variance ($R^2=0.53$ in the rarest band; $\rho=0.68$ with log rank).

\subsection*{Redundant in Running Text}
In full running context, swapping a word for another word in the same rarity band incurs a \emph{smaller} loss for rare words ($\approx0.95\to0.65$ bits/token, $\rho=-0.30$ with log rank) because surrounding text has already established the topical setting. Cold-start encoding and running-text redundancy reflect two sides of the same mutual information: they reconcile Voita et al.~\cite{voita2019}---who showed rare tokens strongly shape surrounding representations---with findings that models are resilient to local context ablation~\cite{khandelwal2018,oconnor2021}, since a rare word can carry substantial passage information even when the rest of the passage already conveys much of it.

\begin{figure}[!tbp]\centering
\includegraphics[width=\linewidth]{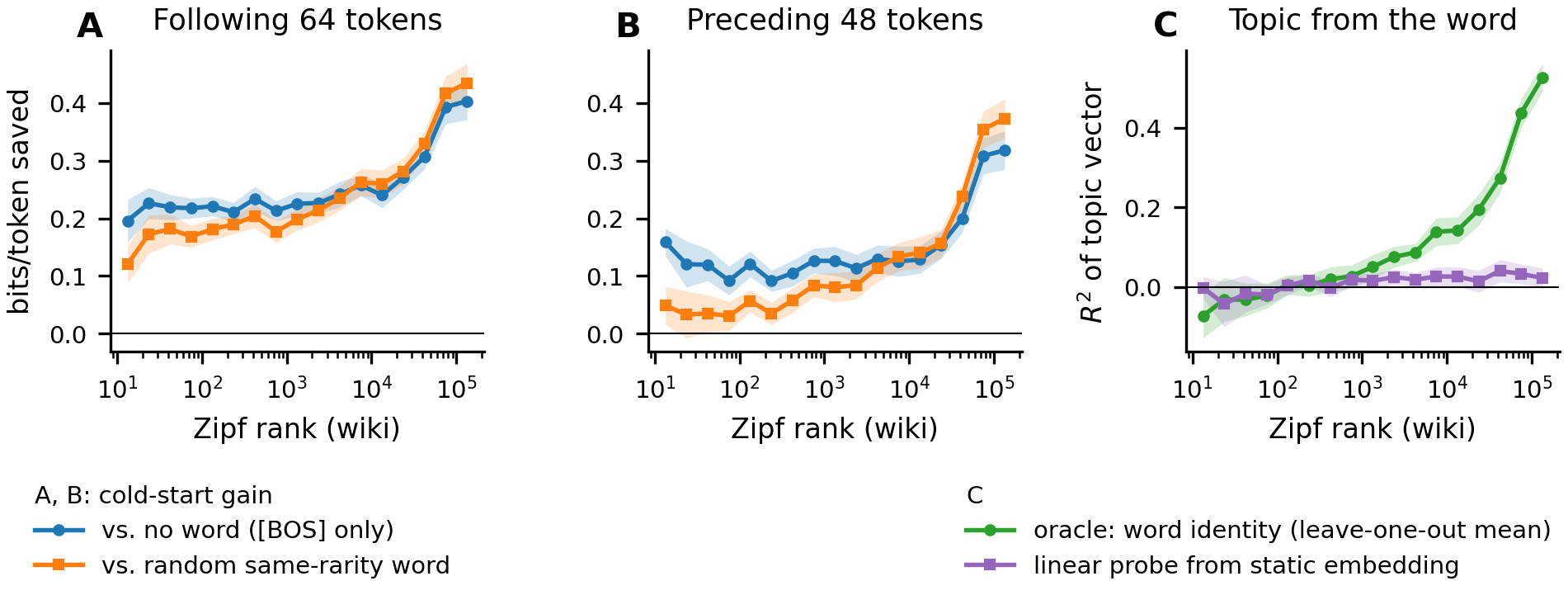}
\caption{\textbf{Rare words as compressed context} in Phi-3.5-mini (1{,}234 Wikipedia words, 10 occurrences each, 12{,}340 occurrences).
\textbf{A}: bits per token saved on the following 64 tokens when the model sees only [BOS]$+w$, relative to [BOS] alone (blue circles) or to [BOS]$+$ a random word from the same rarity band (orange squares). The saving relative to a same-rarity word grows from $0.12$ (frequent) to $0.43$ bits/token (rare; Spearman $\rho=0.54$ with log rank).
\textbf{B}: the same for the preceding 48 tokens ($\rho=0.60$).
\textbf{C}: share of variance ($R^2$) of the passage topic vector (layer-16 hidden states around the occurrence, excluding $w$, projected on a 64-dimensional topic basis) that is fixed by word identity (green; leave-one-out mean over the word's other occurrences; up to $R^2=0.53$ in the rarest bin, $\rho=0.68$) vs.\ linearly decodable from $w$'s static input embedding (purple; ridge, 5-fold cross-validation grouped by word; $\rho=0.11$).
Points are quarter-decade rank bins; shaded bands are 95\% CIs ($\pm1.96$ bootstrap SE over words).}
\label{fig:encode}
\end{figure}

\section{Signatures inside language models}
\label{sec:models}

\subsection*{Embedding Isolation and Per-Type Capacity}
\begin{figure}[!tbp]\centering
\includegraphics[width=\linewidth]{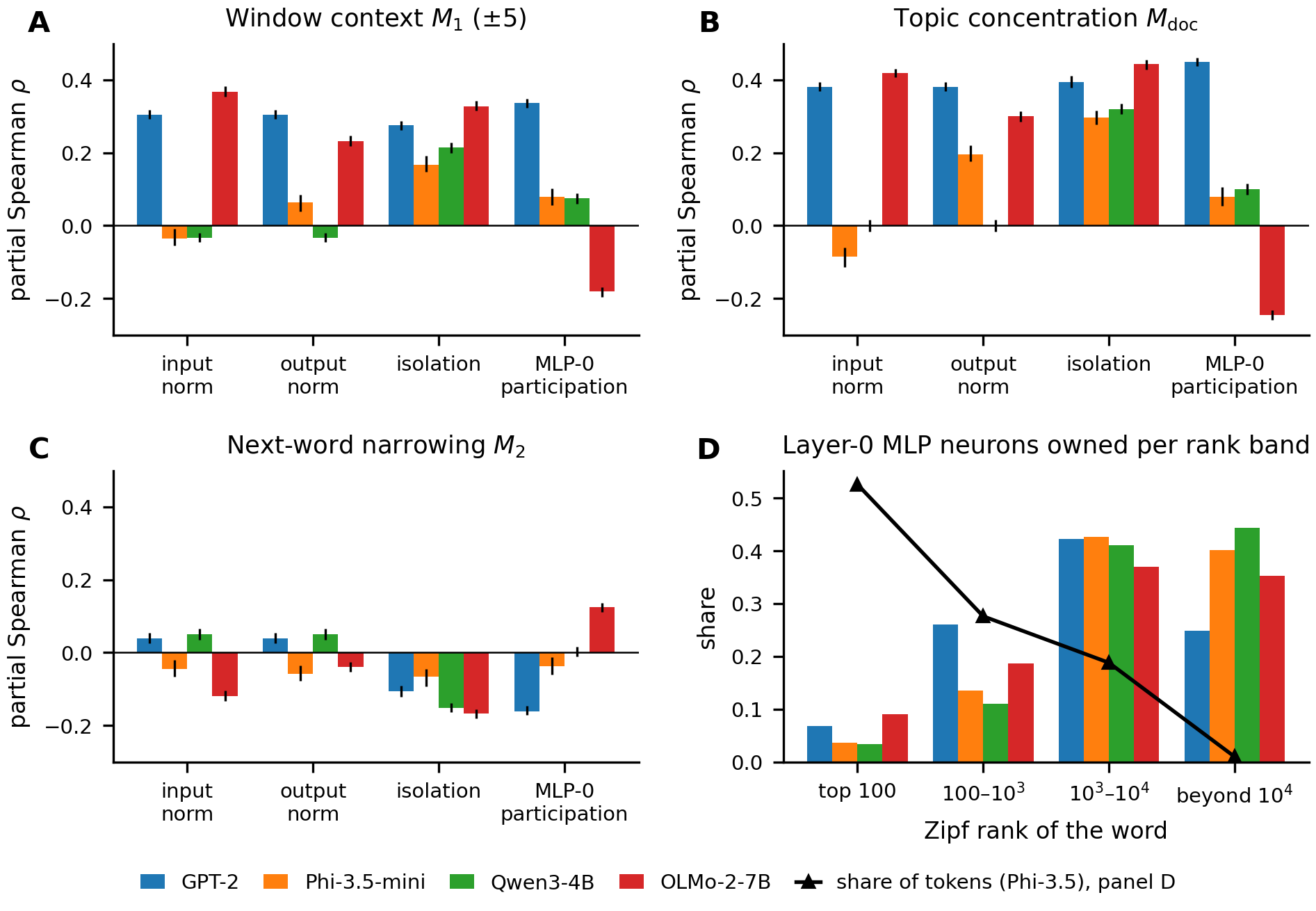}
\caption{\textbf{Embedding geometry and neuron allocation track context specificity} in GPT-2, Phi-3.5-mini, Qwen3-4B and OLMo-2-7B.
\textbf{A}--\textbf{C}: partial Spearman $\rho$ between four per-word embedding properties and the word's context measure, controlling log Zipf rank and word length, for \Mone\ $\pm5$ (\textbf{A}), \Mdoc\ (\textbf{B}) and \Mtwo\ (\textbf{C}). Properties: input-embedding norm, output-embedding norm, isolation ($1-$ mean cosine similarity to the 10 nearest neighbours) and participation ratio of the layer-0 MLP response. Words per model: 17{,}712 (GPT-2), 7{,}259 (Phi-3.5; 7{,}258 in C), 19{,}738 (Qwen3), 19{,}705 (OLMo-2) in A and C; 15{,}542, 6{,}199, 16{,}434 and 16{,}423 in B. Error bars: 95\% bootstrap percentile CIs (200 resamples). Isolation correlates positively with \Mdoc\ in all four models ($\rho=0.40/0.30/0.32/0.44$) and negatively with \Mtwo.
\textbf{D}: share of layer-0 MLP neurons whose most-exciting word falls in each rank band (bars, per model) vs.\ the band's share of tokens (triangles, Phi-3.5): the top 100 words carry $46$--$53\%$ of tokens but own only $3.4$--$9.0\%$ of neurons, while words beyond rank $10^4$ ($1$--$4\%$ of tokens) own $24.9$--$44.4\%$.}
\label{fig:weights}
\end{figure}

Controlling for Zipf rank and word length, words with higher context specificity occupy more isolated regions of static embedding space, measured as $1$ minus mean cosine similarity to the 10 nearest neighbors. This holds across GPT-2~\cite{radford2019}, Phi-3.5~\cite{abdin2024}, Qwen3-4B~\cite{yang2025qwen3}, and OLMo-2-7B~\cite{olmo2024} (partial Spearman $\rho$ with \Mdoc\ of $0.40/0.30/0.32/0.44$), while reversing sign for next-word narrowing (Fig.~\ref{fig:weights}A--C), complementing broader work on frequency-shaped embedding geometry~\cite{gao2019,ethayarajh2019,zhou2021,puccetti2022}. Assigning each first-layer MLP neuron to the word that excites it most reveals capacity allocated per type rather than per token: the top 100 words ($46$--$53\%$ of tokens) claim only $3.4$--$9.0\%$ of neurons, whereas words beyond rank $10^4$ ($1$--$4\%$ of tokens) claim $24.9$--$44.4\%$, consistent with type-specific context storage~\cite{geva2021,liu2025}.

\subsection*{Warp: Rare Words Reach Further}
Swapping a word for a same-rarity word and measuring hidden-state displacement over the next 64 tokens shows that long-range displacement relative to short-range increases with rank across layers in Phi-3.5 ($\rho=0.56$--$0.70$), whereas immediate short-range displacement ($1$--$4$ tokens) is stronger for frequent words ($\rho=-0.18$ to $-0.62$). Displacement decays with token distance $t$ approximately as $t^{-\beta}$ (where $\beta$ denotes the positive decay exponent; Table~\ref{tab:r2}), with layer-16 exponents $\beta=0.66/0.62/0.51$ from frequent to rare tercile---extending distance-decay observations from gradient sensitivity~\cite{green2026} by resolving how decay varies with rarity.

\subsection*{Second-Model Replication (Qwen3-4B)}
Repeating the warp, cold-start, and marginal-statistics analyses on Qwen3-4B ($1{,}193$ words, $17{,}895$ occurrences on the same corpus slice) reproduces every primary finding with the same sign at roughly $75$--$90\%$ of Phi-3.5's magnitude, including the distance-decay ordering across rarity terciles (Table~\ref{tab:r2}). Because this replication uses the same word set and corpus slice as Phi-3.5, it tests architectural generality on shared evaluation data rather than a disjoint corpus. Two secondary measures do not replicate reliably and are reported as Phi-only: linear topic decoding from static embeddings (weak in both models with sign flips) and overall warp-magnitude trends.

\begin{table}[t]\centering\small
\begin{tabular}{lcc}
\toprule
effect (Spearman $\rho$ with log rank unless stated) & Phi-3.5 & Qwen3-4B\\
\midrule
warp reach (long / short range), across layers & $0.56$--$0.70$ & $0.47$--$0.63$\\
warp long-range displacement & $0.46$--$0.56$ & $0.29$--$0.38$\\
warp short-range displacement & $-0.18$ to $-0.62$ & $-0.26$ to $-0.50$\\
decay exponent $\beta$ by rarity tercile (mid layer) & $0.66/0.62/0.51$ & $0.64/0.61/0.51$\\
cold-start gain vs.\ same-rarity word, following / preceding & $0.54$ / $0.60$ & $0.42$ / $0.51$\\
topic fixed by word identity (oracle $R^2$, $\rho$ with log rank) & $0.68$ & $0.62$\\
linear probe from static embedding & $0.11$ & $-0.12$\\
\bottomrule
\end{tabular}
\caption{\textbf{Replication in Qwen3-4B} using the same words, corpus slice, and estimators.}
\label{tab:r2}
\end{table}

\begin{figure}[!tbp]\centering
\includegraphics[width=\linewidth]{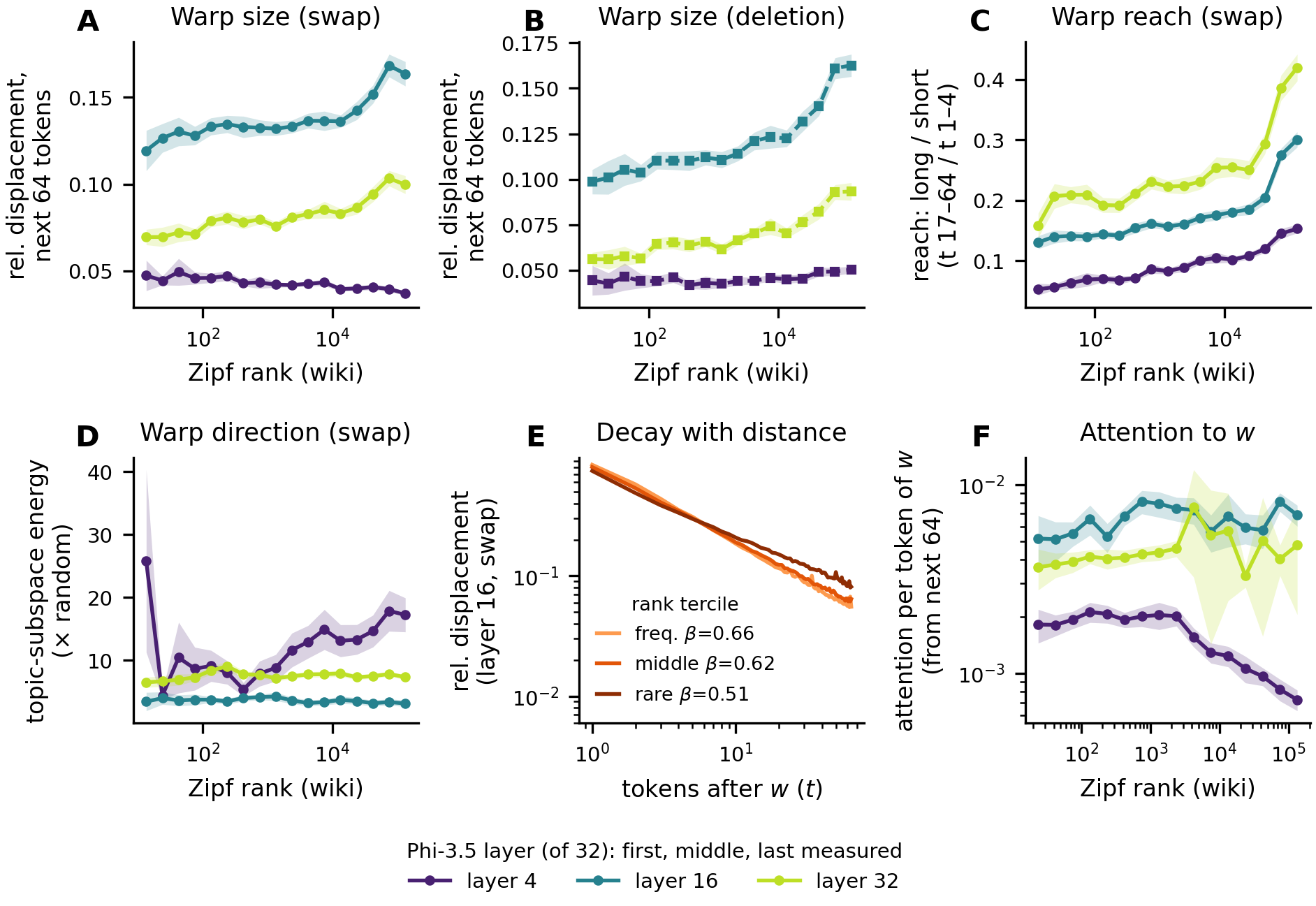}
\caption{\textbf{Context warp in Phi-3.5-mini} (1{,}234 Wikipedia words, 15 occurrences each, 18{,}510 occurrences). Warp is the relative displacement $\|\Delta h\|/\|h\|$ of the hidden states of the next 64 tokens when $w$ is swapped for a random same-rarity word (swap) or deleted (deletion); massive-activation dimensions are excluded. Colours: layers 4, 16 and 32 (first, middle and last of the five measured; layers 8 and 24 are omitted for legibility).
\textbf{A}: warp size, swap; \textbf{B}: warp size, deletion. \textbf{C}: warp reach, mean displacement at $t=17$--$64$ divided by that at $t=1$--$4$; it rises with rank at every layer ($\rho=0.56$--$0.70$ across all five layers).
\textbf{D}: warp direction, the fraction of displacement energy in a 64-dimensional topic subspace (top principal components of document-mean hidden states), divided by its random expectation.
\textbf{E}: mean displacement vs.\ distance $t$ (layer 16, swap) by rank tercile; decay $t^{-\beta}$ with $\beta=0.66/0.62/0.51$ from frequent to rare, so rare words' influence decays more slowly.
\textbf{F}: attention that the next 64 tokens pay to $w$, per token of $w$ (subset of 400 words, 2{,}000 occurrences).
Points are quarter-decade rank bins; shaded bands are 95\% CIs ($\pm1.96$ bootstrap SE over words).}
\label{fig:warp}
\end{figure}

\section{Rarity is specificity, not abstraction}
\label{sec:abstract}

To test whether moving to rarer units leads toward abstract or compositional concepts, we evaluated five unit types under criteria fixed before analysis, as operational proxies rather than an exhaustive definition of abstraction. On Brysbaert concreteness norms, concreteness peaks in the mid-frequency range; at matched rank, abstract words provide \emph{less} topical specificity than concrete words (\Mdoc\ $-1.4$ to $-1.9$ bits) while narrowing the next word \emph{more} ($+0.5$ to $+1.0$ bits), consistent with topical diffuseness~\cite{hoffman2013}. Among phrases, lexicalized collocations ($\mathrm{NPMI}\ge0.5$, e.g.\ \emph{world war}) sit $+1.0$--$1.3$ bits above the word curve at matched frequency, whereas compositional n-grams (e.g.\ \emph{and the}) fall below it---shifting with lexical status rather than abstractness.

Sparse-autoencoder (SAE) features and sentence- or paragraph-level ``ideas'' follow the same pattern. Across GPT-2 layers and TopK SAEs~\cite{gao2024sae} trained on Phi-3.5, feature frequencies are lognormal rather than power-law, rarer features activate on fewer distinct tokens (trigger diversity $\rho=-0.23$ to $-0.30$), and abstraction tracks network \emph{depth} rather than rarity~\cite{tenney2019,jin2025}. Clustering 182k Phi-3.5 layer-24 sentence representations (with article means subtracted and benchmarked against a spectrum-matched Gaussian null) yields lognormal cluster frequencies across granularities: frequent clusters span more articles ($\rho=-0.59$/$-0.72$), topics, and phrasings, whereas rare clusters are more specific and better predict the next sentence's cluster. Naming ideas across 3{,}000 paragraphs with Qwen2.5-14B~\cite{qwen2024} ($18{,}574$ mentions, $8{,}939$ merged ideas) also produces lognormal frequencies ($\mathrm{LR}=-5.0$, $p<10^{-6}$, rank exponent $0.41$--$0.51$), but a shuffled-paragraph control yields a comparable exponent ($0.38$--$0.55$) and a second extractor shows low agreement ($\mathrm{Jaccard}=0.09$), indicating that the labeler rather than the text drives the shape, with generic labels (such as ``social hierarchy'' or ``gradual change'') appearing most frequently ($\rho=-0.50$ with source breadth).

\begin{figure}[!tbp]\centering
\includegraphics[width=\linewidth]{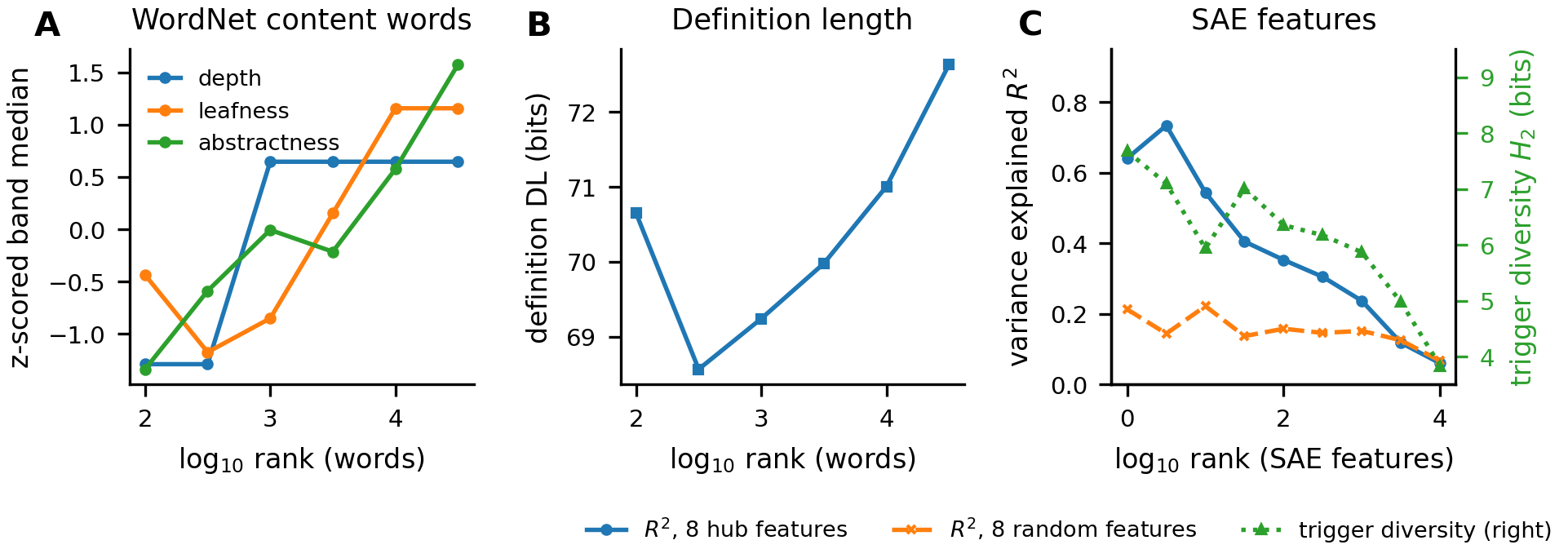}
\caption{\textbf{Specificity, not composition.}
\textbf{A}: $z$-scored band medians of WordNet depth, leafness and abstractness vs.\ $\log_{10}$ Zipf rank (half-decade bands) for 43{,}841 WordNet content words. Leafness ($\rho=+0.26$, partial $+0.21$) and depth ($+0.13$, partial $+0.09$) rise with rank. Abstractness band medians also rise, but its word-level correlation is weak ($\rho=+0.08$) and vanishes after controlling character length and log polysemy (partial $0.01$).
\textbf{B}: median description length of the WordNet definition (bits) changes by only $\approx4$ bits on a $\approx70$-bit scale (truncated axis).
\textbf{C}: for 11{,}350 active Phi-3.5 layer-16 SAE features in half-decade bands of feature-frequency rank, band-median variance of a feature explained by 8 hub features (top 20\% by frequency; blue circles, left axis) falls from $0.64$--$0.73$ to $0.06$, matching 8 random features ($0.07$; orange crosses, left axis); trigger diversity (green triangles, dotted, right axis; collision (R\'enyi-2) entropy in bits of the tokens on which the feature fires) declines. No CIs are drawn.}
\label{fig:r5}
\end{figure}

Pre-specified tests of specificity versus compositionality (Fig.~\ref{fig:r5}; controlling character length and log polysemy in partial correlations) further point to atomicity rather than hub-based composition. Across $43{,}841$ WordNet~\cite{miller1995} content words, taxonomic specificity rises with rank (leafness $\rho=+0.26$, partial $+0.21$; depth $+0.13$, partial $+0.09$), whereas definition length ($+0.03$, partial $+0.02$) and abstractness ($+0.08$, partial $0.01$) show little word-level trend. Across $11{,}350$ active Phi-3.5 layer-16 SAE features, greedy pursuit requires more frequent ``hub'' features (top 20\% by frequency) to reconstruct rarer features ($\rho=+0.79$), and the variance explained by 8 hubs drops from $0.64$--$0.73$ in the head to $0.06$ in the tail---matching a random dictionary of equal size ($0.07$), so tail features appear nearly orthogonal rather than composed of frequent hubs.

\subsection*{Summary}
Across these operational proxies, rarity brings specificity while generality concentrates in frequent heads and abstraction aligns with network depth rather than Zipf rank. This challenges neural-scaling accounts that assume Zipf-distributed concept ``quanta''~\cite{michaud2023}, because measurable concept-like units are lognormal; re-evaluating reported SAE power-law claims under strict Clauset-style~\cite{clauset2009} lognormal comparisons (e.g.\ on~\cite{peter2025}) remains future work.

\section{Relations are power laws; marginals are lognormal}
\label{sec:zoo}

\begin{figure}[!tbp]\centering
\includegraphics[width=\linewidth]{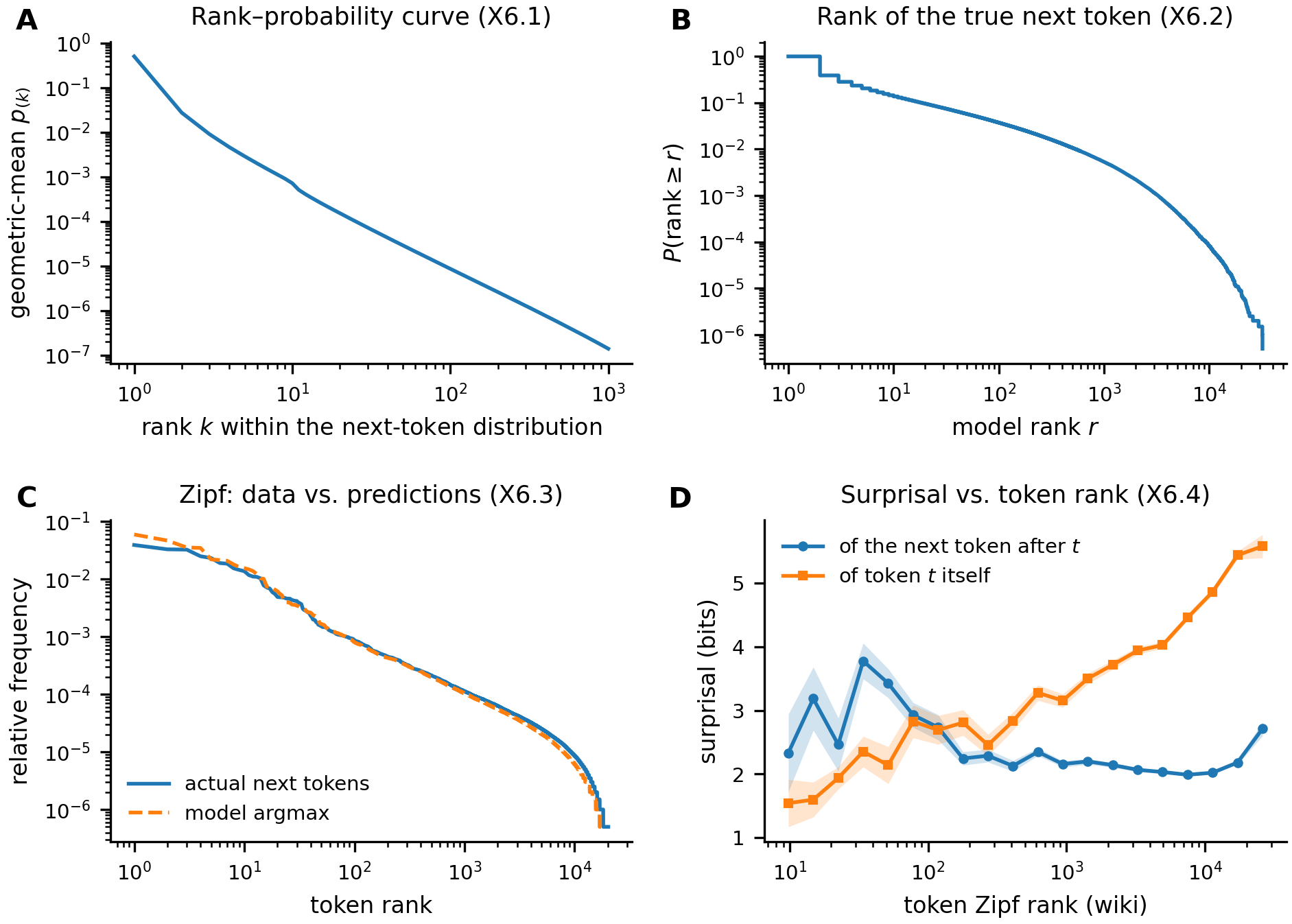}
\caption{\textbf{Power laws in Phi-3.5-mini's outputs} (Wikipedia text, 1{,}997{,}919 predicted positions in windows of 1{,}024 tokens).
\textbf{A}: per-context rank--probability curve, the geometric mean over positions of the $k$-th largest next-token probability, $p_{(k)}\propto k^{-1.80}$ ($R^2=0.999$).
\textbf{B}: complementary CDF $P(\mathrm{rank}\geq r)$ of the model rank of the true next token (all positions); heavy-tailed, but a lognormal fits better than a power law (likelihood-ratio test, Sec.~\ref{sec:data}).
\textbf{C}: rank--frequency (Zipf) curves of the actual next tokens (blue) and of the model's argmax predictions (orange, dashed).
\textbf{D}: mean surprisal (bits) of the token following $t$ (blue) and of token $t$ itself (orange) vs.\ $t$'s Zipf rank among Phi-3.5 tokens; 25 log-spaced rank bins, bands $\pm1$ SE.}
\label{fig:zoo_a}
\end{figure}

\begin{figure}[!tbp]\centering
\includegraphics[width=0.93\linewidth]{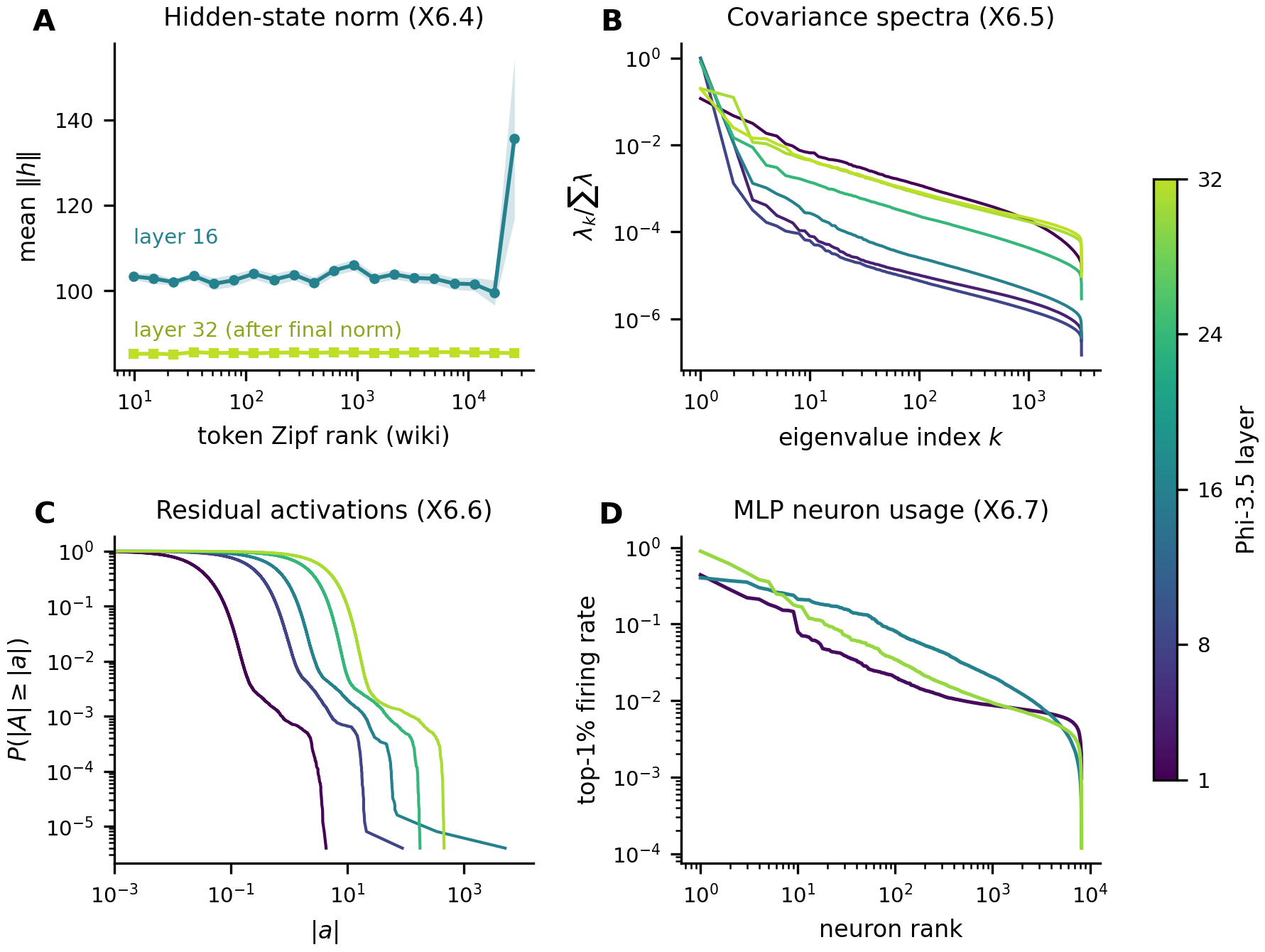}
\caption{\textbf{Hidden states and neurons of Phi-3.5-mini} (same positions as Fig.~\ref{fig:zoo_a}); colour is layer (colour bar).
\textbf{A}: mean hidden-state norm vs.\ token Zipf rank at layer 16 and at layer 32 after the final normalisation (25 log-spaced bins, bands $\pm1$ SE).
\textbf{B}: normalised eigenvalue spectra of the hidden-state covariance at layers 1, 4, 8, 16, 24, 31, 32; power laws $\lambda_k\propto k^{-0.62\ldots-0.77}$.
\textbf{C}: CCDF of absolute residual-stream activations at layers 1, 8, 16, 24, 31 (250{,}112 sampled values per layer); lognormal rather than power law at all five layers.
\textbf{D}: rank--frequency curves of MLP neuron usage (fraction of tokens on which a neuron's $|$activation$|$ exceeds the layer's 99th percentile) at layers 2, 16, 30 (8{,}192 neurons each).}
\label{fig:zoo_b}
\end{figure}

\begin{figure}[!tbp]\centering
\includegraphics[width=\linewidth]{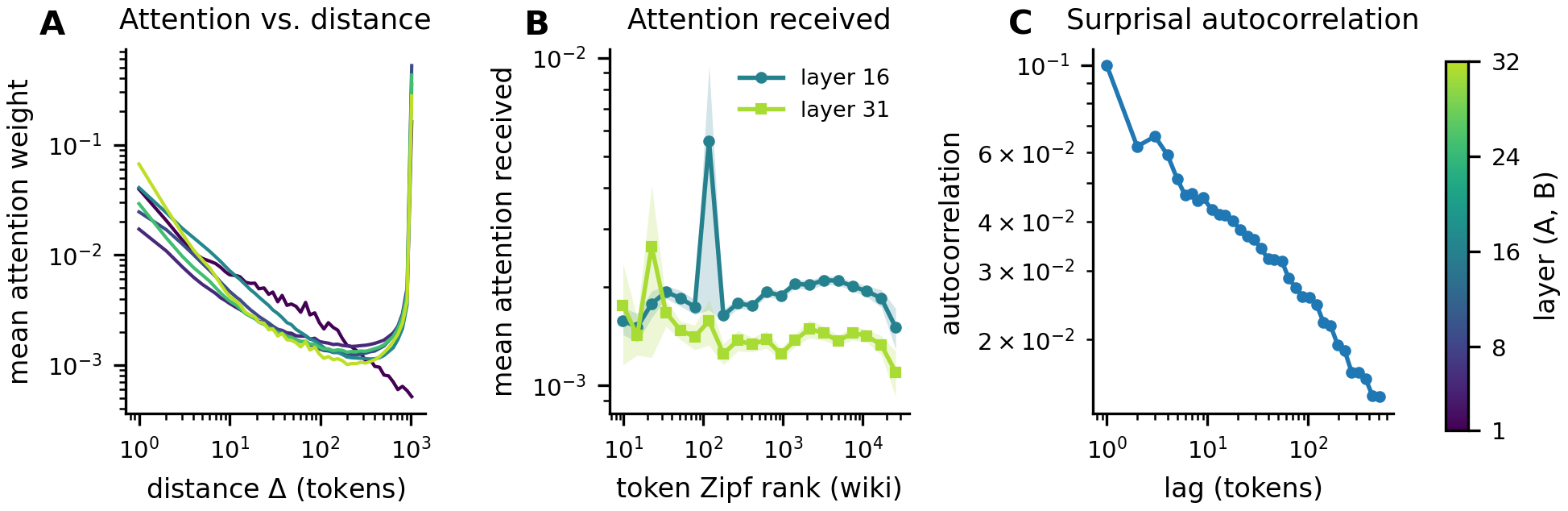}
\caption{\textbf{Attention and sequence statistics of Phi-3.5-mini.}
\textbf{A}: mean attention weight vs.\ query--key distance $\Delta$ (200 sequences of 1{,}024 tokens) at layers 1, 5, 9, 17, 25, 32 (colour bar); power law $\Delta^{-0.40\ldots-0.67}$ over $\Delta\le256$; the rise as $\Delta$ approaches the window length comes from late queries attending to the first positions (attention sink).
\textbf{B}: mean attention received by a token vs.\ its Zipf rank at layers 16 and 31 (25 log-spaced bins, bands $\pm1$ SE).
\textbf{C}: autocorrelation of position-detrended surprisal vs.\ lag, $\propto\mathrm{lag}^{-0.28}$.
Across Figs.~\ref{fig:zoo_a}--\ref{fig:zoo_c}: relations (rank--probability, spectra, distance decay, autocorrelation) follow power laws, whereas none of 18 marginal distributions passes the power-law test (11 lognormal, 7 undecided). The eigenvalue spectra of the 130 weight matrices (not shown) agree: refitted with the exact continuous MLE of Sec.~\ref{sec:data}, none passes (111 lognormal, 19 undecided), and their tail exponents are poorly determined (95\% CI wider than 1 for 53 of 130).}
\label{fig:zoo_c}
\end{figure}

Surveyed across 2M tokens in Phi-3.5 (Figs.~\ref{fig:zoo_a}--\ref{fig:zoo_c}), clean power laws appear consistently in \emph{relations}:
\begin{itemize}
\item per-context rank--probability curves, $p_{(k)}\propto k^{-1.80}$ ($R^2=0.999$);
\item hidden-state covariance spectra, $\lambda_k\propto k^{-0.62\ldots-0.77}$;
\item attention weight versus distance, $\Delta^{-0.40\ldots-0.67}$;
\item surprisal autocorrelation, $\mathrm{lag}^{-0.28}$, and warp versus distance.
\end{itemize}

In contrast, under strict Clauset-style tests, \textbf{none} of 18 marginal distributions in Phi-3.5 qualifies as a power law (11 lognormal, 7 undecided, with residual activations lognormal at all five tested layers), and 0 of 13 in Qwen3-4B qualify (8 lognormal, 5 undecided), with token frequencies and attention weights heavy-tailed but undecided. Fitting with the \texttt{powerlaw} package earlier produced exponents near $3.0$ due to an $x_{\min}$-boundary artifact, shifting middle-layer activations and MLP firing rates to lognormal once corrected---a reminder that heavy-tailed marginals should not be conflated with power laws in scale-free LLM theories~\cite{martin2021,lintegmark2017}.


\section{No document-scale break: a lesson about rulers}
\label{sec:ladder}

\begin{figure}[!tbp]\centering
\includegraphics[width=\linewidth]{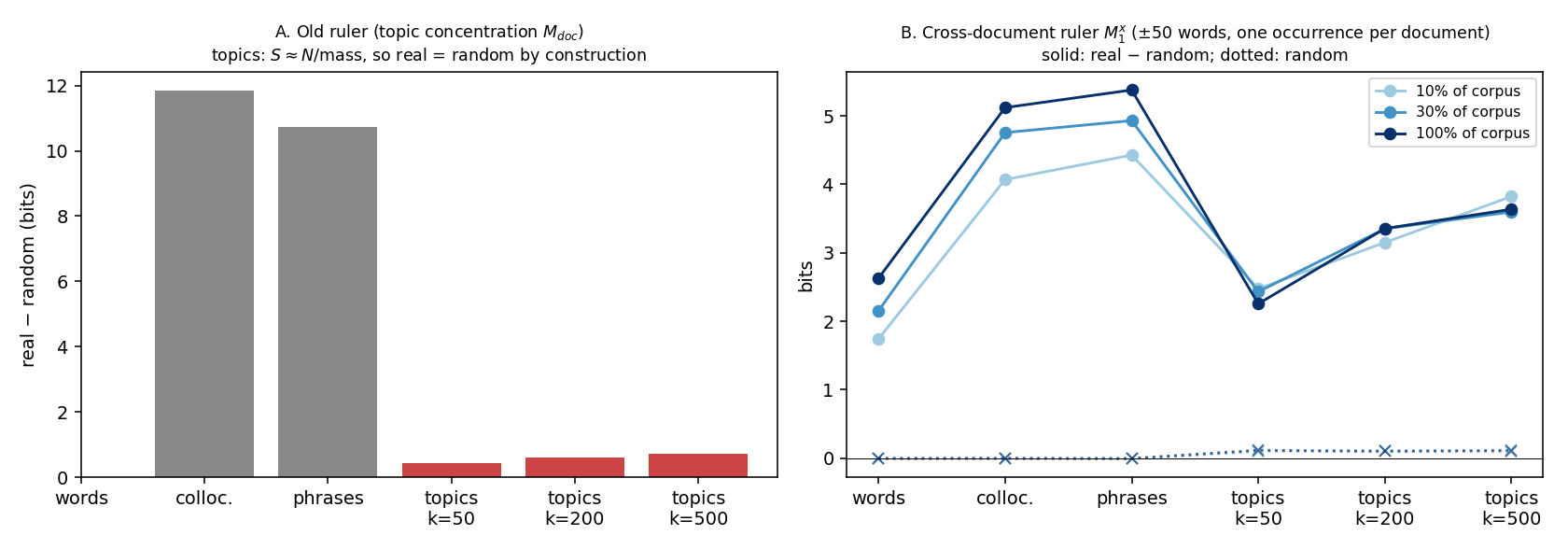}
\caption{\textbf{The unit ladder under two rulers} (English Wikipedia). Rungs: words, collocations, recurring phrases and document topic clusters at $k=50/200/500$.
\textbf{A}: real minus size-matched random (bits) under topic concentration \Mdoc\ (grey: n-gram units; red: topics). Collocations ($+11.8$) and phrases ($+10.7$) look strongly structured while topics score only $+0.4$--$0.7$ bits, because for a topic $S\approx N/\sum_{d\in T}\ell_d$ is fixed by its token mass (real $=$ random by construction). No size-matched random control was computed for single words under this ruler, so that rung has no bar.
\textbf{B}: cross-document window context \Mx\ ($\pm50$ words outside the unit's span, at most one occurrence per document) on 10\%, 30\% and 100\% of the corpus (light to dark blue). Solid lines: real minus random. Dotted lines: random baseline, $0.0$--$0.1$ bits for all subsets. At 100\% every rung stands above random: words $+2.6$, collocations $+5.1$, phrases $+5.4$, topics $+2.3/+3.4/+3.6$ bits, peaking at phrases.}
\label{fig:r6}
\end{figure}

Comparing units of increasing scale---words, collocations, recurring phrases, and document topic clusters---against size-matched random baselines using topic concentration \Mdoc\ makes collocations ($+11.8$ bits) and phrases ($+10.7$ bits) appear strongly structured while topics score only $+0.4$--$0.7$ bits (Fig.~\ref{fig:r6}A). That apparent cliff is algebraic: because a topic spans every token of its constituent documents ($\mathrm{cnt}_d=\ell_d$, $p_d=\ell_d/N$, where $\ell_d$ is document length and $N$ is total corpus length), the estimator reduces to
\[
S \approx \frac{N}{\sum_{d\in T} \ell_d},
\]
so any set of documents $T$ with the same total mass produces the same value.

Replacing \Mdoc\ with cross-document window context \Mx---computing \Mone\ at $\pm50$ words outside the unit's own span with at most one occurrence per document (and one random anchor per document across 50 member documents for topics)---eliminates the artifact (Fig.~\ref{fig:r6}B). Every rung shows clear structure above random controls ($0.0$--$0.1$ bits): $+2.6$ bits for words, $+5.1$ for collocations, $+5.4$ for phrases, and $+2.3/+3.4/+3.6$ bits for topics at $k=50/200/500$, peaking at phrases and declining smoothly toward topics. Across 10/30/100\% corpus subsets, n-gram gaps grow by $\approx0.45$ bits per $3\times$ increase in corpus size as more tail units qualify while topic gaps remain flat; frequency exponents shift gradually across unit sizes ($1.76/1.70/1.67$ for words, $2.24/2.16/2.13$ for collocations, $2.71/2.71/2.55$ for phrases); topic coherence rises with SVD dimension ($2.9/3.5/3.8$ bits at 20/100/300 dimensions); and document-kNN hubness remains below a covariance-matched Gaussian ($k$-occurrence skew $1.9$ vs.\ $2.4$).

\section{Discussion}

Along Zipf's rank axis, frequency falls as $r^{-1}$ while topical specificity rises as $r^{+0.2\text{--}0.3}$, trading occurrence for specificity without a matching trend in immediate next-word predictability. Language models reflect this topical law by encoding specificity per type (embedding isolation and MLP allocation), unpacking rare words in cold starts, and propagating their influence further in hidden states, while relying less on them in running text where surrounding context already supplies the topic. Rather than extending smoothly into abstract concepts, rarity tracks specificity and atomicity across our operational tests, while abstraction aligns more closely with network depth.

Inside models, scale-free behavior characterizes relations (spectra, rank--probability curves, and distance decay) rather than marginal distributions, which are predominantly lognormal---a combination consistent with multiplicative cascades rather than a single self-similar fractal, though formal multifractal modeling is left to future work. Likewise, corpus statistics show no document-scale cliff under a scale-consistent ruler, whereas a companion check on Phi-3.5 (outside this paper's main claims) indicates sharp drops in attention and hidden-state influence across document boundaries, pointing to a boundary learned by the model rather than imposed by raw corpus counts.

\subsection*{Limitations and Next Steps}
Key limitations and open directions include:
\begin{itemize}
\item Only two languages (both Germanic) are examined, with measurable word ranks extending to roughly $10^5$ and word-level ranks mapped onto model subword tokenizations.
\item Model experiments cover Phi-3.5 and Qwen3-4B (with Qwen reusing Phi's corpus slice), WordNet first senses, and SAEs trained on 20M tokens; static and linear probes also cannot capture contextual nonlinear composition.
\item Future work includes a generative topic-mixture or multiplicative-cascade account of the $\sim r^{0.2}$ exponent, additional languages, training-checkpoint tracking of embedding isolation, and contextual tests of composition.
\end{itemize}

\appendix
\section{Audit of an earlier analysis}
An earlier analysis reported that rarer words live in fewer topics ($\rho=-0.99$), but a token-shuffled null reproduced $-1.00$ without topics, showing that $1.07$ of the reported $1.28$-bit drop came from a sample-size artifact. Every measure in this paper therefore uses a pair-based estimator at fixed $n$ reported as excess over a shuffled null.

\section*{Acknowledgments}
This work used Anvil at Purdue University through allocation CIS240536 from the Advanced Cyberinfrastructure Coordination Ecosystem: Services \& Support (ACCESS) program~\cite{boerner2023access}, which is supported by U.S. National Science Foundation grants \#2138259, \#2138286, \#2138307, \#2137603, and \#2138296.

\section{Reproducibility}
Analysis scripts and pre-specification records are available from the author on request (\texttt{x1\_context.py}, \texttt{x5\_warp.py}, \texttt{x7\_encode.py}, \texttt{x6\_plfit\_refit.py}, \texttt{r2\_qwen.py}, \texttt{r3\_build\_german.py}, \texttt{r5\_complexity.py}, \texttt{r6\_ladder\_fs.py}), with all model weights and corpora accessed read-only.

\end{document}